\documentclass[11pt]{article}
\usepackage[preprint]{acl}
\usepackage{microtype}
\usepackage{booktabs}
\usepackage{array}
\usepackage{amsmath}
\usepackage{amssymb}
\usepackage{graphicx}
\usepackage{xcolor}
\usepackage{tikz}
\usetikzlibrary{arrows.meta,fit,shapes.geometric,decorations.pathreplacing}
\definecolor{pfg}{HTML}{1D1D1F}\definecolor{pbg}{HTML}{F2F2F5}\definecolor{psub}{HTML}{6E6E73}\definecolor{pfaint}{HTML}{B4B4BA}\definecolor{pline}{HTML}{C8C8CE}\definecolor{ppast}{HTML}{E07B39}\definecolor{pfut}{HTML}{3D7DCA}%
\usepackage[english,bidi=default]{babel}
\babelfont{rm}[Extension=.otf,UprightFont=*-Regular,ItalicFont=*-Italic,BoldFont=*-Bold,BoldItalicFont=*-BoldItalic]{TeXGyreTermesX}
\babelprovide[import]{hebrew}
\babelfont[hebrew]{rm}[Extension=.otf,UprightFont=*-Medium,ItalicFont=*-MediumItalic,BoldFont=*-Bold,BoldItalicFont=*-BoldItalic]{DavidCLM}                 %
\newfontfamily\trfont[Extension=.ttf,UprightFont=*-Regular,ItalicFont=*-Italic,BoldFont=*-Bold,BoldItalicFont=*-BoldItalic]{CharisSIL}                  %
\newfontfamily\samfont{NotoSansSamaritan-Regular.ttf}[Path=fonts/]   %
\newcommand{\heb}[1]{\foreignlanguage{hebrew}{#1}}
\newcommand{\sam}[1]{\foreignlanguage{hebrew}{\samfont #1}}  %
\newcommand{\sh}[1]{{\trfont\itshape #1}}          %
\newcommand{\cell}[1]{\ensuremath{\langle}{\scshape #1}\ensuremath{\rangle}}   %
\newcommand{\tib}[1]{{\trfont\itshape #1}}         %

\title{Morphological Discovery in Sister Reading Traditions: The Waw-Consecutive in Samaritan Hebrew}

\author{Morris Alper$^1$ \quad Letizia Cerqueglini$^2$ \quad Christian Canu H{\o}jgaard$^3$ \quad Martijn Naaijer$^4$ \\
  $^1$University of Miami \quad $^2$Tel Aviv University \\
  $^3$Fjellhaug International University College \quad $^4$University of Zurich}

\begin{document}
\maketitle

\begin{abstract}
Biblical Hebrew is known mostly through reading traditions, including the Jewish Masoretic Text (MT) and the Samaritan Pentateuch (SP). The two largely share a consonantal text but differ in unwritten pronunciation, which hides differences in their morphology.
Annotated corpora largely describe the SP in Masoretic categories, an external framework that can obscure Samaritan Hebrew as a variety in its own right.
Building on recent digitization of the Samaritan reading tradition, we propose a method for morphological discovery: we \emph{project} MT labels onto aligned SP words, \emph{verify} them by inverting a model that predicts the Samaritan pronunciation from the consonants and a label, and \emph{discover} where labels must split or merge.
In a case study of the \emph{waw-consecutive}, the method recovers differences described by the grammars, including some marked only by vowels and participles pronounced like finite verbs. It also measures a vowel change described by the grammars: after \emph{w-} `and', the first vowel changes in 40\% of the \emph{qatal} forms that begin with a vowel, mostly in the verb `be' and in causative verbs. Some verbs have two Samaritan forms where the MT has one, a distinction that MT labels miss and that grammars describe in some cases.
We will release our code and data for reproducibility.

\end{abstract}

\section{Introduction}
\suppressfloats[t]%
\begin{table}[t]
\centering\footnotesize\setlength{\tabcolsep}{3pt}
\resizebox{\columnwidth}{!}{%
\begin{tabular}{@{}lllr@{}llr@{}lc@{}}
\toprule
& & \multicolumn{3}{l}{Tiberian (MT)} & \multicolumn{3}{l}{Samaritan (SP)} & \\
\cmidrule(r){3-5}\cmidrule(l){6-8}
\multicolumn{9}{@{}l}{\emph{yiqtol} (future) vs.\ \emph{wayyiqtol} (past)} \\
strong & `will reign' & \heb{יִמְלֹךְ} & & \tib{yimlōḵ} & \sam{ࠉࠌࠋࠊ} & & \sh{yimlåk} & \\
& `and reigned' & \heb{וַיִּמְלֹךְ} & \tib{way-} & \tib{yimlōḵ} & \sam{ࠅࠉࠌࠋࠊ} & \sh{w-} & \sh{yimlåk} & $=$ \\
\addlinespace[3pt]
I-y & `will bear' & \heb{תֵּלֵד} & & \tib{tēlēḏ} & \sam{ࠕࠋࠃ} & & \sh{tēlåd} & \\
& `and bore' & \heb{וַתֵּלֶד} & \tib{wat-} & \tib{tēleḏ} & \sam{ࠅࠕࠋࠃ} & \sh{w-} & \sh{tā̊låd} & $\neq$ \\
\midrule
\multicolumn{9}{@{}l}{\emph{qatal} (past) vs.\ \emph{wəqatal} (future)} \\
III-h & `was' & \heb{הָיָה} & & \tib{hāyâ} & \sam{ࠄࠉࠄ} & & \sh{ayya} & \\
& `and will be' & \heb{וְהָיָה} & \tib{wə-} & \tib{hāyâ} & \sam{ࠅࠄࠉࠄ} & \sh{w-} & \sh{ēyya} & $\neq$ \\
\bottomrule
\end{tabular}}
\caption{Verb forms in the two traditions, in original orthography (Hebrew and Samaritan script) and conventional transcriptions (terms: Table~\ref{tab:terms}). After the conjunction \emph{w-} `and', the two conjugations appear to switch tense (the \emph{waw-consecutive}): \emph{wayyiqtol} narrates the past and \emph{wəqatal} refers to the future.
$=$/$\neq$: whether the Samaritan form without \sh{w-} is the same as its counterpart.}%
\label{tab:verbal}
\end{table}
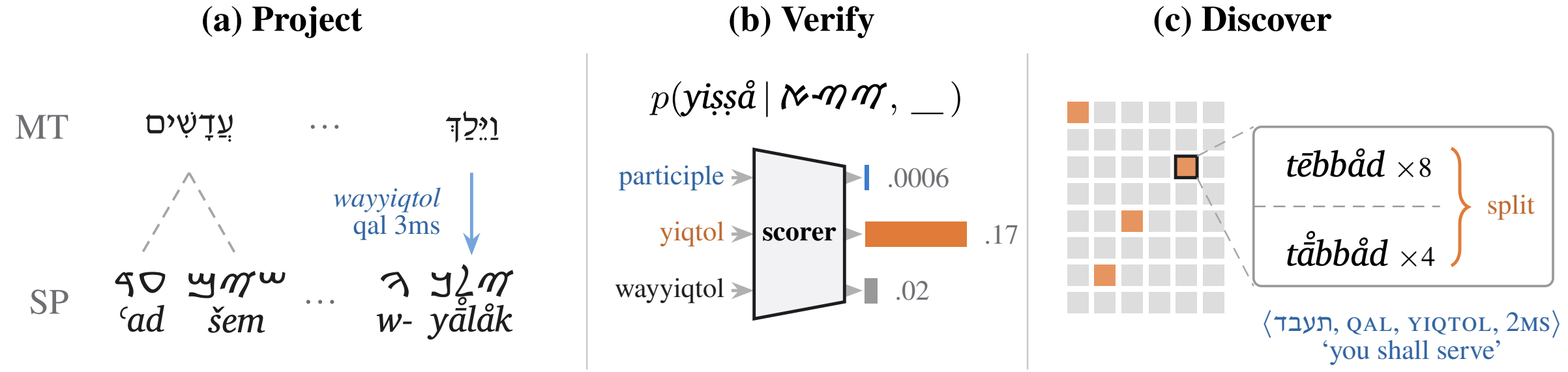
\begin{figure*}[t]
\centering
\resizebox{\textwidth}{!}{%
\begin{tikzpicture}[
  font=\footnotesize\color{pfg},
  w/.style={inner sep=2pt, minimum height=8mm, align=center},
  wp/.style={w},
  chip/.style={draw=pfg!45, fill=white, rounded corners=2pt, inner sep=1.5pt, inner xsep=2.5pt, font=\footnotesize, align=center},
  flag/.style={chip, draw=ppast, fill=ppast!15, line width=0.8pt},
  tag/.style={rounded corners=1.5pt, inner sep=1.2pt, font=\scriptsize, draw=pfg!45, fill=pbg},
  hd/.style={font=\small\bfseries, anchor=base},
  lab/.style={font=\footnotesize, text=psub},
  sm/.style={font=\scriptsize, text=psub},
  al/.style={densely dashed, draw=pfg!40, line width=0.6pt},
  flow/.style={-{Stealth[length=2mm]}, line width=0.8pt, draw=pfg!35},
]
\node[hd] at (8mm,27mm) {(a) Project};
\node[lab, anchor=east] at (-9.5mm,18.5mm) {MT};
\node[lab, anchor=east] at (-9.5mm,3mm) {SP};
\node[w]  (m2) at (-0.2mm,18.5mm) {\heb{עֲדָשִׁים}};
\node[lab] at (11.8mm,18.5mm) {\dots};
\node[wp] (m1) at (24.8mm,18.5mm) {\heb{וַיֵּלַךְ}};
\node[w]  (s2) at (-4.5mm,3mm) {\sam{ࠏࠃ}\\[-1pt]\sh{ʿad}};
\node[w]  (s3) at (4mm,3mm) {\sam{ࠔࠉࠌ}\\[-1pt]\sh{šem}};
\node[lab] at (11.4mm,3mm) {\dots};
\node[wp] (s1) at (24.8mm,3mm) {\sam{ࠉࠋࠊ}\\[-1pt]\sh{yā̊låk}};
\node[w, draw=none, fill=none, anchor=east, inner xsep=0.5pt] (sw) at ([xshift=-0.3mm]s1.west) {\sam{ࠅ}\\[-1pt]\sh{w-}};
\draw[al] (m2.south) -- (s2.north); \draw[al] (m2.south) -- (s3.north);
\draw[flow, draw=pfut!70] (m1.south) -- (s1.north);
\node[sm, anchor=east, align=right, text=pfut!80!black] at (23.4mm,10.8mm) {\emph{wayyiqtol}\\[-1pt]qal 3ms};
\draw[pline] (35mm,-3mm) -- (35mm,25mm);
\node[hd] at (54mm,27mm) {(b) Verify};
\foreach \y/\l/\tc in {14/participle/pfut!80!black, 9/yiqtol/ppast!85!black, 4/wayyiqtol/pfg} {
  \node[anchor=east, font=\scriptsize, text=\tc, inner sep=1pt] at (47.6mm,\y mm) {\l};
  \draw[flow] (47.8mm,\y mm) -- (49.8mm,\y mm);
  \draw[flow] (57.8mm,\y mm) -- (59.4mm,\y mm);}
\draw[draw=pfg, line width=0.8pt, fill=pbg] (49.8mm,1.5mm) -- (49.8mm,16.5mm) -- (57.8mm,15mm) -- (57.8mm,3mm) -- cycle;
\node[font=\scriptsize\bfseries] at (53.8mm,9mm) {scorer};
\node[font=\footnotesize] at (54.5mm,21mm) {$p($\sh{yiṣṣå}$\,|\,$\sam{ࠉࠑࠀ}$,\,\underline{\hspace{0.9em}}\,)$};
\foreach \y/\v/\len/\st in {14/.0006/0.4/pfut, 9/.17/9/ppast, 4/.02/1.1/pfg!45} {
  \fill[\st] (59.6mm,{\y mm - 1.1mm}) rectangle ++(\len mm,2.2mm);
  \node[sm, anchor=west] at ({59.8mm + \len mm},\y mm) {\v};}
\draw[pline] (74mm,-3mm) -- (74mm,25mm);
\node[hd] at (93.0mm,27mm) {(c) Discover};
\foreach \i in {0,...,5} \foreach \j in {0,...,7} {
  \pgfmathsetmacro{\h}{(\i==1 && \j==1) || (\i==4 && \j==5) || (\i==2 && \j==3) || (\i==0 && \j==7) ? 1 : 0}
  \ifdim\h pt>0.5pt \fill[ppast!80] ({77.5mm+\i*2.4mm},{2mm+\j*2.4mm}) rectangle ++(1.9mm,1.9mm);
  \else \fill[pfg!15] ({77.5mm+\i*2.4mm},{2mm+\j*2.4mm}) rectangle ++(1.9mm,1.9mm); \fi}

\draw[pfg, line width=0.8pt] (87.1mm,14mm) rectangle ++(1.9mm,1.9mm);
\draw[pfg!45, line width=0.6pt, rounded corners=2pt] (94.0mm,4.4mm) rectangle (120.5mm,18.5mm);
\node[font=\footnotesize, anchor=west] at (95.5mm,15.2mm) {\sh{tēbbåd} {\scriptsize$\times$8}};
\draw[pfg!45, densely dashed] (94.0mm,11.45mm) -- (110.5mm,11.45mm);
\node[font=\footnotesize, anchor=west] at (95.5mm,7.6mm) {\sh{tā̊bbåd} {\scriptsize$\times$4}};
\draw[ppast, line width=0.8pt, decorate, decoration={brace, amplitude=1.5mm}] (111.5mm,16.6mm) -- (111.5mm,6.2mm);
\node[sm, anchor=west, text=ppast!85!black, align=left] at (113.3mm,11.4mm) {split};
\node[sm, anchor=north, align=center, text=pfut!80!black] at (108mm,3.6mm) {\cell{\heb{תעבד}, qal, yiqtol, 2ms}\\[-1pt]`you shall serve'};
\draw[pfg!40, densely dashed] (89.0mm,15.9mm) -- (94.0mm,18.5mm);
\draw[pfg!40, densely dashed] (89.0mm,14mm) -- (94.0mm,4.4mm);
\end{tikzpicture}}
\caption{Our method. \textcolor{pfut}{Blue}: the MT analysis; \textcolor{ppast}{orange}: where the Samaritan pronunciation points elsewhere. (a)~The MT and SP texts are aligned (their word division can differ, as in Gen 25:34) and each SP word inherits the analysis of its MT counterpart. (b)~A pronunciation scorer, trained to predict the SP pronunciation from the consonants and a label, gives the probability of the attested pronunciation under each label: the MT participle \heb{יֹצֵא} `is going out' (Exod 7:15) is pronounced \sh{yiṣṣå}, which fits \emph{yiqtol} (`will go out') better than a participle. (c)~Within each cell (words with the same MT analysis), we look for Samaritan forms that fall into two groups; a cell whose words are pronounced in two different forms (such as \sh{tēbbåd} and \sh{tā̊bbåd} above) suggests a Samaritan distinction not encoded in the MT labels.}
\label{fig:pipeline}
\end{figure*}

Biblical Hebrew has been transmitted through reading traditions that diverged over centuries. Jewish communities read the Masoretic Text (MT) in the Tiberian tradition, the pronunciation recorded with vowel signs by scholars in Tiberias (the Masoretes, 8th--10th c.\ CE; \citealp[15--17]{khan2020tiberian}). The \emph{Samaritans}, a small religious community of about 860 people in Israel and Palestine \citep{usdos2024israel,usdos2024wbg}, preserve their own reading tradition of the Pentateuch (Genesis--Deuteronomy). It reflects a Hebrew dialect spoken around the end of the Second Temple period (1st c.\ CE; \citealp[\S\S0.4, 1.0.1]{benhayyim2000grammar}; \citealp{florentin2013ehll}). Hebrew is written mainly with consonants \citep{daniels1990fundamentals}; the vowels were passed down orally, with optional vowel signs added later and, in the Samaritan tradition, used inconsistently \citep[\S\S0.6--0.9]{benhayyim2000grammar}. The consonantal texts of the two traditions differ only occasionally, but their pronunciations differ substantially, particularly in the vowels, which are central to Hebrew morphology.

Samaritan Hebrew developed separately from the Tiberian tradition, providing independent evidence for the history of Hebrew, but grammars~\citep{gesenius1910grammar,jouon2006grammar} and annotated corpora~\citep{roorda_bhsa_2023} of Biblical Hebrew focus on the Tiberian tradition. Samaritan forms have often been classified by Tiberian criteria, making them appear to be deviations from the Masoretic system, an approach \citet[\S0.17]{benhayyim2000grammar} calls inadequate. We ask: Can we use computational methods to discover Samaritan morphology on its own terms?

Our test case is the \emph{waw-consecutive}: after the conjunction \emph{w-} `and',\footnote{Samaritan forms follow the transcription of Ze'ev Ben-Hayyim, whose grammar is the standard description of Samaritan Hebrew; Tiberian forms follow the academic style of the Society of Biblical Literature (Appendix~\ref{app:transcr}). Hebrew script without vowel signs gives the SP spelling unless marked as MT.} verbs seemingly switch tense, with \emph{wayyiqtol} narrating the past and \emph{wəqatal} typically future\footnote{The terms \emph{past} and \emph{future} in this paper refer to forms that may express more complex combinations of tense, aspect, and mood in Biblical Hebrew \citep{cook2012time}.} (Table~\ref{tab:verbal}; Table~\ref{tab:terms} lists the terms we use). The Samaritan tradition lacks the gemination (consonant doubling) and stress shifts that mark the Tiberian forms (\S\ref{sec:background}), but the grammars describe vowel patterns that distinguish past from future in some verb classes~\citep{benhayyim2000grammar,florentin2013ehll,kantor2020development}.

Building on the recent digitization of the Samaritan Pentateuch (SP) and its reading tradition~\citep{hojgaard2026sp,naaijer2024textfabric}, we propose a method for \emph{morphological discovery} in three steps (Figure~\ref{fig:pipeline}). We \emph{project} MT analyses onto Samaritan words through word alignment (Figure~\ref{fig:pipeline}a). We \emph{verify} them with a \emph{pronunciation scorer}, a model that gives the probability of a word's pronunciation given its consonants and an analysis: scoring the attested pronunciation under every label shows where another label fits better (Figure~\ref{fig:pipeline}b). We \emph{discover} where Samaritan forms split or merge by grouping the forms that share an MT analysis (Figure~\ref{fig:pipeline}c). If we hide the MT tense, \emph{wayyiqtol} and \emph{yiqtol} forms of the same verb should split as the grammars describe; if we keep every MT label, splits suggest new distinctions that are not encoded by MT categories.

The method recovers the weak-verb classes known to have distinct past and future forms after \sh{w-} (II-w/y, I-y and III-h; \citealp{benhayyim2000grammar}) without using the MT tense. It also flags words that the grammars describe as pronounced like another verb form, such as the MT participle \heb{יצא} `is going out' (Tiberian \tib{yōṣēʾ}) pronounced \sh{yiṣṣå} `will go out'. It also measures patterns that the grammars describe with examples: the first vowel of \emph{qatal} forms that begin with a vowel changes after \sh{w-} in some verbs, mostly `be' (\sh{ayya} `was' : \sh{wēyya} `and will be') and causative verbs, and some verbs have two forms where the MT has one, a distinction that labels copied from the MT miss (\S\ref{sec:beyond}).

We will release our code and data (\S\ref{sec:release}).

\section{Background}\label{sec:background}

\paragraph{The reading traditions.} We use \emph{MT} for the Masoretic Text with its Tiberian vocalization, and \emph{SP} for the Samaritan Pentateuch together with its reading tradition. The Samaritans' Bible consists of the Pentateuch alone, so the comparison covers these five books (about 5,850 verses and 80,000 words in each version). The two consonantal texts differ in more than 6,000 variants \citep[\S0.4]{benhayyim2000grammar}; \citet[\S2.1]{florentin2025samaritan} count 4,200 that affect the content. Both traditions underwent sound changes, including the notable loss of most guttural consonants (ʾ, h, ḥ, ʿ) in Samaritan Hebrew, so words often differ in consonant sounds as well as vowels, e.g., \heb{היה} `was' is Tiberian \tib{hāyâ} and Samaritan \sh{ayya}. Samaritan manuscripts have a vowel-pointing system, but it never became obligatory and is used inconsistently \citep[\S\S0.6--0.9]{benhayyim2000grammar}; the full vocalization survives in the community's oral reading tradition, transcribed by \citet{benhayyim1977words}. Appendix~\ref{app:ling-bg} gives more historical background.

\begin{table}[t]
\centering\footnotesize\setlength{\tabcolsep}{3pt}
\resizebox{\columnwidth}{!}{%
\begin{tabular}{@{}lll@{}}
\toprule
\multicolumn{3}{@{}l}{\emph{Verb forms}} \\
\emph{qatal} (perf) & suffix conjugation & past: `he did' \\
\emph{yiqtol} (impf) & prefix conjugation & future: `he will do' \\
\emph{wayyiqtol} & \emph{wa-}\,+\,short prefix conj.\ (\tib{way-yi-}) & past: `and he did' \\
\emph{wəqatal} & \emph{w-}\,+\,\emph{qatal} & future: `and he will do' \\
w\,+\,\emph{yiqtol} & \emph{w-}\,+\,\emph{yiqtol} & future: `and he will do' \\
jussive & short prefix conjugation & wish: `may he do' \\
participle (ptc) & & present: `is doing' \\
\midrule
\multicolumn{3}{@{}l}{\emph{Root classes} (by the weak consonant of the root)} \\
strong & no weak consonant & \emph{mlk} `reign' \\
I-y & first consonant \emph{y} & \emph{yšb} `sit' \\
II-w/y & second consonant \emph{w} or \emph{y} & \emph{qwm} `rise' \\
III-h & third consonant \emph{h} & \emph{hyh} `be' \\
I-n, I-ʾ & first consonant \emph{n}, \emph{ʾ} & \emph{ntn} `give' \\
\bottomrule
\end{tabular}}
\caption{Terms used in this paper. \emph{wayyiqtol} and w\,+\,\emph{yiqtol} are different forms: both are spelled \emph{w-}\,+\,prefix conjugation, but they differ in tense. Abbreviations in parentheses are those of the BHSA, the annotated MT corpus we use (\S\ref{sec:data}). Person, gender and number are written 1/2/3, m/f/c(ommon), s/p: 3ms `he', 1cs `I', 3cp `they'.}
\label{tab:terms}
\end{table}

\paragraph{The verbal system.} Hebrew morphology, like that of other Semitic languages, is largely non-concatenative: words interleave a root of (typically) three consonants with templates consisting of vowels, gemination, and affixes; these templates are used for inflection and  derivation. For example, Tiberian \tib{mālaḵ} `he reigned', \tib{yimlōḵ} `he will reign', \tib{meleḵ} `king'. Verbs come in derivational stems (\emph{binyanim}: \emph{qal}, the basic stem; \emph{nifʿal}, mostly passive; \emph{piʿel}, often intensive; \emph{hitpaʿel}, reflexive; \emph{hifʿil}, causative). Table~\ref{tab:terms} lists terms used in this paper to describe the Hebrew verbal system. After a special use of `and', the \emph{waw-consecutive}, the short prefix conjugation gives \emph{wayyiqtol}, the narrative past, and \emph{qatal} gives \emph{wəqatal}, mostly future; the regular conjunction `and' (Tiberian \tib{wə-}, Samaritan \sh{w-}) comes before the same conjugations without this change of tense. In Tiberian, \emph{wayyiqtol} is also marked by gemination (Table~\ref{tab:verbal}) and stress.

\paragraph{Prior accounts.} In the Samaritan tradition, the conjunction itself (\emph{w-}) is the same in the waw-consecutive as the regular conjunction: it causes no gemination or stress shift, so Tiberian \tib{wayyišmōr} `and he kept' and \tib{wəyišmōr} `and he will keep' are both Samaritan \sh{wyišmår} \citep[\S2.9.4]{benhayyim2000grammar}. The waw-consecutive is therefore usually said to be neutralized \citep{florentin2013ehll}. Yet the verb itself keeps a ``remnant'' of the opposition in its vowels in some \emph{root classes}, groups of verbs whose root has a weak consonant in the same position: III-h (third consonant \emph{h}), II-w/y (second consonant \emph{w} or \emph{y}) and I-y (first consonant \emph{y}; Table~\ref{tab:terms}), as in `will bear' vs.\ `and bore' in Table~\ref{tab:verbal}. Even in these classes, not every verb has distinct forms \citep[\S\S2.9.6--2.9.8]{benhayyim2000grammar}. How these forms arose is unclear: they have been explained as old variants of the prefix vowel put to new use \citep[\S2.9.8]{benhayyim2000grammar} or by analogy with \emph{qatal} \citep{florentin1996studies,florentin2013ehll,kantor2020development}, and we suggest that they may instead continue the old Semitic past form, the preterite (Appendix~\ref{app:ling-bg}). Either way, they have to be analyzed on their own terms.

\paragraph{Related work.} \emph{Annotation projection} transfers labels from an annotated text to its translation through word alignment \citep{yarowsky2001inducing,agic2016multilingual}, and the Bible, available in parallel in more than 830 language varieties \citep{mayer2014creating}, is a standard source for projecting morphology \citep{nicolai2019learning}. We also project within the Bible, but between two reading traditions of the same text, rather than between translations, to reveal morphological differences between varieties of Biblical Hebrew. Unlike unsupervised morphology learning from raw forms \citep{goldsmith2001unsupervised,wiemerslage2021findings}, we start from the projected cells and look for those that split, revealing morphological distinctions absent from the MT annotation.
Our pronunciation scorer is a morphologically conditioned grapheme-to-phoneme model: it predicts a word's pronunciation from its letters and its morphological analysis. Like the pseudo-vocalization model of ReNikud \citep{melichov2026renikud}, it predicts the phonemes at each letter, which keeps them aligned with the spelling; Phonikud \citep{kolani2026phonikud} and Hebrew diacritizers \citep{shmidman2020nakdan} instead predict vowel marks. Unlike these models, we use ours to score known pronunciations under alternative analyses, to test the labels.

\section{Data}\label{sec:data}\label{sec:tf}\label{sec:link}
We use the Text-Fabric \citep{Roorda_2019} edition of the SP \citep[v7.5.0;][]{naaijer2024textfabric,hojgaard2026sp}, which contains the consonantal text and Ben-Hayyim's transcription of the Samaritan pronunciation \citep{benhayyim1977words}. The consonantal text was provided by Stefan Schorch and is based on transcriptions of MS Dublin, Chester Beatty Library 751 (Gen 1--Deut 32:36a) and MS Garizim 1 (Deut 32:36b--34:12) \citep{schorch2018sp}. The vocalized transcription was extracted from the printed volume using Claude Opus 5.5 \citep{anthropic2026claude}, and the output was manually checked against the original; we corrected further errors (\S\ref{sec:method}).
The Text-Fabric SP dataset also includes morphological labels, which were created as follows: (1)~MT features were imposed on SP words with the same consonants; (2)~for words unique to the SP, the morphology was reconstructed from model predictions; (3)~the dataset was tested for consistency; and (4)~it was corrected on the basis of the critical apparatus and notes of the \emph{Biblia Hebraica Quinta} \citep{bhq}, \citet{benhayyim1977words}, and \citet{florentin2025samaritan}. Since these labels are thus largely derived from the MT, we instead use the labels of the \emph{Biblia Hebraica Stuttgartensia Amstelodamensis} (BHSA), the standard annotated MT corpus \citep{roorda_bhsa_2023}, for a direct comparison of SP and MT morphology.

\section{Method}\label{sec:method}

Our method has three steps (Figure~\ref{fig:pipeline}).

\paragraph{Project (Figure~\ref{fig:pipeline}a).} We start by giving each SP word the analysis of the MT word aligned to it as a starting point, to be tested and refined in following steps. To handle occasional differences in word sequence, we align each verse with the Needleman--Wunsch algorithm \citep{needleman1970general} and keep the ${\sim}$75k pairs whose consonants are identical or differ only in vowel letters, excluding digitization errors (Appendix~\ref{app:align}). Excluded pairs are mostly cases where the SP has another form of the verb (\heb{בחר} \sh{bār} `chose' for MT \heb{יבחר} `will choose', Deut 12:5) or another verb (\heb{וידבר} `and he spoke' for MT \heb{ויאמר} `and he said', Exod 7:8).

We group SP words with the same full MT analysis into \emph{cells}:\footnote{When present, cells also separate pronominal suffixes: \heb{וַיַּכֵּהוּ} `and he struck him' and \heb{וַיַּךְ} `and he struck' are in different cells. PGN: person, gender, number.}
\begin{center}\cell{lexeme, binyan, verb form, pgn}\end{center}
For example, the cell \cell{\heb{הלך}, qal, wayyiqtol, 3ms} holds every SP word that the MT analyzes as the qal \emph{wayyiqtol} 3ms of \heb{הלך} (MT \heb{וַיֵּלֶךְ} `and he went'); it contains SP \sh{wyā̊låk} 38 times.

To study the waw-consecutive, we compare \emph{paired} cells, two cells that differ only in tense: each \emph{wayyiqtol} cell with the bare \emph{yiqtol} cell of the same verb and person, and each w\,+\,\emph{qatal} cell with the bare \emph{qatal} cell.\footnote{The BHSA has no separate \emph{wəqatal} or jussive labels: \emph{wəqatal} is \emph{qatal} after \emph{w-}, and jussives fall in \emph{yiqtol} cells (\S\ref{sec:disagree}).} For \heb{הלך}, the \emph{wayyiqtol} cell contains \sh{wyā̊låk} and its paired \emph{yiqtol} cell \sh{yēlåk}, so Samaritan has distinct past and future forms for this verb; for \heb{מלך} `reign', both contain \sh{yimlåk} (once \sh{w-} is removed), so Samaritan uses the same form for both (Table~\ref{tab:verbal}). For each pair, we measure how often a form of the first cell never occurs in the second (\S\S\ref{sec:res-wayq}--\ref{sec:res-weqatal}).

\paragraph{Verify (Figure~\ref{fig:pipeline}b).} Next, we test whether each word's Samaritan pronunciation fits its MT label. A \emph{pronunciation scorer} gives the probability of a pronunciation $s$ given the word's consonants $c$ (its SP spelling) and a label $f$, such as a verb form, with the other MT labels held constant: $p(s \mid c, f)$. Since the consonants are given, the scorer in effect predicts the vowels, gemination and lost gutturals. It is a logistic regression per consonant (Appendix~\ref{app:reading}; 88\% of held-out words predicted exactly). Most words fit their MT label, so it learns the typical pronunciation of each label. Bayes' rule then gives the probability of each label:
\begin{equation*}
p(f \mid c, s) \propto p(s \mid c, f)\, p(f),
\end{equation*}
where the prior $p(f)$ is how often each label occurs: overall for verb forms, and in the verb's other occurrences for the binyan, which is largely a property of the verb. A word is flagged when its MT label has a low probability, as in label-noise detection \citep{northcutt2021confident}. For example, the MT participle \heb{יצא} `is going out' is pronounced \sh{yiṣṣå} in Samaritan. The scorer gives this pronunciation 0.17 as a \emph{yiqtol} form but 0.0006 as a participle, for which it expects \sh{yā̊ṣå}, so \emph{yiqtol} is far more probable.

Our method is thus a \emph{generative} classifier: it models the pronunciation given the label and applies Bayes' rule. Label-error detection methods such as confident learning \citep{northcutt2021confident} typically use a \emph{discriminative} classifier, which predicts the label directly from the form. We use the generative approach because it is interpretable: the scorer gives the form expected under the MT label (for a participle of \heb{יצא}, the Samaritan participle \sh{yā̊ṣå}; Tiberian \tib{yōṣēʾ}), which a specialist can compare with the attested \sh{yiṣṣå}, while a discriminative classifier gives only a label. We test this choice in \S\ref{sec:res-relabel} against two alternatives: a discriminative classifier, a character n-gram detector that predicts the label directly from the Samaritan form; and the surprisal $-\log p(s \mid c, f_{\text{MT}})$, which uses the scorer under the MT label alone and so is high for any unusual pronunciation.

\begin{table*}[t]
\centering\footnotesize\setlength{\tabcolsep}{4pt}
\begin{tabular}{@{}llrr@{\hspace{1.5em}}lll@{}}
\toprule
 & & & & \multicolumn{3}{l}{Example (commonest forms, occurrences)} \\
\cmidrule(l){5-7}
Class & Binyan & Pairs & $\neq$ & Verb & Samaritan wayyiqtol : yiqtol & MT \\
\midrule
II-w/y & qal & 24 & 70\% & rise 3ms & \sh{wyā̊qåm} (24) : \sh{yēqom} (12) & \heb{וַיָּקָם} : \heb{יָקֻם} \\
I-y & qal & 18 & 60\% & bear 3fs & \sh{wtā̊låd} (36) : \sh{tēlåd} (5) & \heb{וַתֵּלֶד} : \heb{תֵּלֵד} \\
III-h & qal & 24 & 42\% & be 3fs & \sh{wtā̊ʾi} (15) : \sh{tēyyi} (52) & \heb{וַתְּהִי} : \heb{תִּהְיֶה} \\
\midrule
II-w/y & hifʿil & 16 & 13\% & bring 3ms & \sh{wyībi} (17) : \sh{yībi} (5) & \heb{וַיָּבֵא} : \heb{יָבִיא} \\
I-y & hifʿil & 8 & 3\% & beget 3ms & \sh{wyūləd} (35) : \sh{yūləd} (1) & \heb{וַיּוֹלֶד} : \heb{יוֹלִיד} \\
I-n & qal & 27 & 3\% & give 3mp & \sh{wyittēnu} (10) : \sh{yittēnu} (3) & \heb{וַיִּתְּנוּ} : \heb{יִתְּנוּ} \\
I-ʾ & qal & 12 & 1\% & say 1cp & \sh{wnā̊ʾūmər} (5) : \sh{nā̊ʾūmər} (1) & \heb{וַנֹּאמֶר} : \heb{נֹּאמַר} \\
strong & qal & 31 & 5\% & reign 3ms & \sh{wyimlåk} (8) : \sh{yimlåk} (1) & \heb{וַיִּמְלֹךְ} : \heb{יִמְלֹךְ} \\
strong & piʿel& 10 & 1\% & speak 3ms & \sh{wyēdabbər} (139) : \sh{yēdabbər} (16) & \heb{וַיְדַבֵּר} : \heb{יְדַבֵּר} \\
\bottomrule
\end{tabular}
\caption{MT wayyiqtol and bare yiqtol in Samaritan, by root class. A pair is a wayyiqtol cell and the yiqtol cell of the same verb, binyan, person, gender, number and suffix. Pairs: number of pairs with occurrences in both cells. $\neq$: \% of wayyiqtol occurrences (not pairs) whose Samaritan form never occurs in the paired yiqtol cell. Top: classes where Ben-Hayyim reports distinct Samaritan past forms (in the qal); bottom: classes and binyanim where past and future have the same forms, including the hifʿil of II-w/y and I-y. All classes in Table~\ref{tab:app-wayq}.}
\label{tab:wayq}
\end{table*}

\paragraph{Discover (Figure~\ref{fig:pipeline}c).} We also look for morphological distinctions in the SP beyond the MT categories: cells whose SP words are pronounced in two different forms. For simplicity, we look only for binary splits: a cell splits when it has two forms, each occurring at least twice (in cells with at least four occurrences); the few cells with more than two forms are first grouped by edit distance (Appendix~\ref{app:align}). To test it, we first apply it where the answer is known: we merge each pair of cells (\emph{wayyiqtol} and \emph{yiqtol}) and ignore the MT tense, so the two forms should separate past from future in the classes where Ben-Hayyim reports distinct past forms (\S\ref{sec:discovery}). We then search cells in which every MT label, tense included, and the SP spelling are the same. There, two forms of the same verb point to a distinction the MT lacks, such as \sh{tā̊bbåd} vs.\ \sh{tēbbåd} `you shall serve' (\S\ref{sec:beyond}).

\paragraph{Manual checks.} Because the consonantal text may license multiple interpretations (\heb{וילך} `and he went' or `and he will go'), even in context, a specialist in Samaritan Hebrew among the authors checked whether Samaritan readings reflect a different interpretation, judging the tense or mood (past, future, jussive, prescriptive) of 130 SP verbs from their verse, with the MT vowels hidden by default (Appendix~\ref{app:expert}). We also checked 455 forms against Ben-Hayyim's printed transcription, most of them unusual forms found by our method, and corrected 185 digitization errors, most of them a spurious \sh{ē} next to \sh{š} (Appendix~\ref{app:expert}). All counts use the corrected forms. The maintainers of the digitized edition have included these corrections, and further errors they found from them, in a new release (v7.5.1; 215 corrections in all).

\section{Results}\label{sec:results}
We first test whether the method recovers differences between the Tiberian and Samaritan traditions described by the grammars (\S\ref{sec:res-known}), and then use it to look beyond the MT labels (\S\ref{sec:res-new}).

\subsection{Recovering known differences}\label{sec:res-known}
\paragraph{Past and future after \emph{w-}.}\label{sec:res-wayq}\label{sec:res-project}
Ben-Hayyim reports that after \emph{w-}, Samaritan past and future forms are distinct in some weak root classes (II-w/y, I-y and III-h) and identical in others (\S\ref{sec:background}). Our comparison of paired cells recovers this observation (Table~\ref{tab:wayq}). For each pair of a \emph{wayyiqtol} cell and its \emph{yiqtol} cell, we count the \emph{wayyiqtol} occurrences whose Samaritan form, without \emph{w-}, never occurs in the \emph{yiqtol} cell: past forms that Samaritan pronounces differently from the future of the same verb. In the three classes Ben-Hayyim names, 42--70\% are pronounced differently, as in \sh{wyā̊qåm} `and he rose' against \sh{yēqom} `he will rise'. In the strong, I-n and I-ʾ verbs, the past usually has the same form as the future (only 1--5\% differ), as in \sh{wyimlåk} `and he reigned' and \sh{yimlåk} `he will reign'. In the three weak classes, the past forms that differ usually have \sh{ā̊} or \sh{ā} after the prefix of the verb (\sh{y-}, \sh{t-}, \sh{n-} or \sh{ʾ-}), and the future \sh{ē} or \sh{i}. In the strong, I-n and I-ʾ verbs, the few past forms that differ (28 occurrences) show no such pattern: only 6 of them have \sh{ā̊} or \sh{ā}, such as \sh{wyā̊ga} `and he touched' (Gen 32:26) against \sh{yigga} `he will touch'.

In II-w/y and III-h verbs, \emph{wayyiqtol} and \emph{yiqtol} also usually differ in the presence of vowel letters (\emph{matres lectionis}), as in \heb{ויקם} `and he rose' against \heb{יקום} `he will rise'. Where the two are spelled alike, they usually share a pronunciation (19 of 22 pairs): \heb{ויחנו} `and they encamped' and \heb{יחנו} `they will encamp' are both usually pronounced \sh{yā̊nnu} after \emph{w-} is removed. In I-y verbs (and \emph{hlk} `go', which inflects like them and is counted with them), only the vowels distinguish past from future: \heb{וילך} and \heb{ילך} are spelled alike but pronounced \sh{wyā̊låk} `and he went' and \sh{yēlåk} `he will go'.

\paragraph{Forms usually used for the other tense.}\label{sec:disagree}
\begin{figure*}[t]\centering\small
\setlength{\tabcolsep}{4pt}
\begin{tabular}{lccccccc}
{\footnotesize SP} & \sam{ࠅࠕࠀࠌࠓ} & \sam{ࠄࠍࠄ} & \sam{ࠀࠌࠕࠉ} & \sam{ࠁࠋࠄࠄ} & \sam{ࠁࠀ} & \sam{ࠀࠋࠉࠄ} & \textbf{\sam{ࠅࠕࠋࠃ}} \\
{\footnotesize Samaritan} & \sh{wtā̊ʾūmər} & \sh{inna} & \sh{ā̊mā̊ti} & \sh{bā̊'lā} & \sh{bā} & \sh{īliyya} & \textbf{\sh{wtā̊låd}} \\[3pt]
{\footnotesize MT} & \heb{וַתֹּאמֶר} & \heb{הִנֵּה} & \heb{אֲמָתִי} & \heb{בִלְהָה} & \heb{בֹּא} & \heb{אֵלֶיהָ} & \textbf{\heb{וְתֵלֵד}} \\
{\footnotesize Tiberian} & \tib{wattˈōmer} & \tib{hinnˈē} & \tib{ʔᵃmāṯˌî} & \tib{vilhˌā} & \tib{bˈō} & \tib{ʔēlˈeʸhā} & \textbf{\tib{wᵊṯēlˌēḏ}} \\[10pt]
{\footnotesize SP} & \sam{ࠏࠋ} & \sam{ࠁࠓࠊࠉ} & \sam{ࠅࠀࠁࠍࠄ} & \sam{ࠂࠌ} & \sam{ࠀࠍࠊࠉ} & \sam{ࠌࠌࠍࠄ} &  \\
{\footnotesize Samaritan} & \sh{ʿal} & \sh{birrūki} & \sh{wibbanni} & \sh{gam} & \sh{ā̊nā̊ki} & \sh{mimminna} &  \\[3pt]
{\footnotesize MT} & \heb{עַל} & \heb{בִּרְכַּי} & \heb{וְאִבָּנֶה} & \heb{גַם} & \heb{אָנֹכִי} & \heb{מִמֶּנָּה} &  \\
{\footnotesize Tiberian} & \tib{ʕal-} & \tib{birkˈay} & \tib{wᵊʔibbānˌeh} & \tib{ḡam-} & \tib{ʔānōḵˌî} & \tib{mimmˈennā} &  \\
\end{tabular}
\caption{Gen 30:3 (words left to right; the SP consonants are identical to the MT here). MT \heb{וְתֵלֵד} is w\,+\,\emph{yiqtol}, `that she may bear'; the Samaritan \sh{wtā̊låd} has the vowels of the \emph{wayyiqtol} (\sh{wtā̊låd} 36$\times$ as \emph{wayyiqtol} vs.\ \sh{tēlåd} 5$\times$ as \emph{yiqtol} in the paired cells). It expresses a wish: the specialist reads it as w\,+\,jussive, Ben-Hayyim as a converted imperfect (\emph{wayyiqtol}) used for the future \citep[142]{benhayyim2000grammar}.}
\label{fig:verse}
\end{figure*}

In eight places, an MT \emph{wayyiqtol} or w\,+\,\emph{yiqtol} has the Samaritan form that the same verb usually has in the other category: six MT w\,+\,\emph{yiqtol} forms have the Samaritan form usual for \emph{wayyiqtol}, and two \emph{wayyiqtol} forms the form usual for \emph{yiqtol} (Table~\ref{tab:dis}). To rule out the SP reading a different tense in these cases, the specialist manually reviewed these verses and found that all eight agree with the MT tense, as do the other 62 prefix verbs reviewed (two of these 62 were judged unclear between future and jussive; Appendix~\ref{app:expert}). The specialist judged three of the eight to be jussives, which express a wish. Num 23:10 \sh{wtā̊ʾi} `and may (my end) be' and Exod 10:12 \sh{wyāl} `and let it come up' are III-h jussives that keep the short form, as in the MT (\citealp[\S2.9.9]{benhayyim2000grammar}; Appendix~\ref{app:expert}). Gen 30:3 \sh{wtā̊låd} `that she may bear' is a w\,+\,jussive for the specialist, and a converted imperfect (\emph{wayyiqtol}) used for the future for Ben-Hayyim \citep[142]{benhayyim2000grammar} (Figure~\ref{fig:verse}).

\begin{table}[t]
\centering\small\setlength{\tabcolsep}{4pt}
\begin{tabular}{@{}lccc@{}}
\toprule
 & Verb form & \multicolumn{2}{c}{Binyan (AUC)} \\
\cmidrule(l){3-4}
Score & position (\%) & Genesis & F\&T \\
\midrule
Generative (ours) & \textbf{1.7} & 0.84 & 0.92 \\
Surprisal & 14.8 & 0.80 & 0.84 \\
Discriminative detector & 9.0 & \textbf{0.90} & \textbf{0.95} \\
\bottomrule
\end{tabular}
\caption{Finding words whose pronunciation fits another label. Verb form: median position of the 14 test occurrences when all verbs are ranked from most to least strongly flagged, in \% from the top (lower is better, random = 50). Binyan: AUC for finding the verbs listed in the Text-Fabric SP (Genesis) and by Florentin \& Tal (F\&T) (higher is better, random = 0.5).}
\label{tab:relabel}
\end{table}

\paragraph{Words pronounced like another verb form.}\label{sec:res-verify}\label{sec:res-relabel}
We test on 14 occurrences of four forms that the grammars describe as pronounced like a different verb form from the MT: the participle \heb{יצא} `is going out' pronounced \sh{yiṣṣå}, a \emph{yiqtol} form (3); \heb{ישב} `dwelling' pronounced \sh{yā̊šåb}, a \emph{qatal} form (5); \heb{הלך} `going' pronounced \sh{ā̊låk} (2); and the \emph{wəqatal} \heb{וידעו} `and they will know' pronounced \sh{wyiddāʾu}, the form of w\,+\,\emph{yiqtol} (4).\footnote{The form is unambiguous: without \emph{w-}, the \emph{yiqtol} is \sh{yiddāʾu} (Lev 23:43) and the \emph{qatal} is \sh{yādāʾu} (7$\times$). The four occurrences are Exod 7:5; 14:4, 18; 29:46. \citet[448--451]{hornkohl2023weyiqtol} lists these and similar I-y forms, along with \sh{wyiddāʾu} in Num 14:31, which our counts leave out because of a digitization error.} For each word, the verification step gives the probability of its MT label given its pronunciation (\S\ref{sec:method}); a low probability means that another label fits the pronunciation better. Of the 16,568 verb occurrences, our method flags 10 of the 14 among the 4\% most strongly flagged verbs (lowest probability of their MT label), where chance would place fewer than one (Table~\ref{tab:relabel}), so the verification step works for three of the four forms. It fails only for the four occurrences of \sh{wyiddāʾu}, whose pronunciation it finds about equally likely as a \emph{qatal} and as a \emph{yiqtol} form.

\paragraph{Binyan.}\label{sec:binyan} Samaritan also reads some verbs in a different binyan from the MT, most often verbs that are passive in the MT but have the vowels of an active binyan in Samaritan. Two sources list such verbs: the binyan tags of the Text-Fabric SP in Genesis (312 of 4,694 verbs differ from the MT), which were corrected following the verbal variants recorded by \citet{schorch2004vokale}, and the notes of \citet{florentin2025samaritan} (67 of 16,567 verbs). The verification step finds them well above chance (AUC 0.84 against Genesis and 0.92 against Florentin \& Tal, where chance is 0.5; Table~\ref{tab:relabel}).

\paragraph{Why predict the pronunciation?} We compare with the surprisal and the discriminative detector (\S\ref{sec:method}). The surprisal, which scores the pronunciation under the MT label alone, is high for any unusual word, including rare or mistranscribed ones: half of the 14 occurrences are only among the 15\% of verbs it flags most strongly, against 2\% with our method. Our method flags only words that another label fits better: \sh{yiṣṣå} is an unusual pronunciation for a participle but a typical one for a \emph{yiqtol} form, while a rare or mistranscribed word does not fit any label well. The discriminative detector does worse for verb forms, placing half of the 14 only among the 9\%, but better for the binyan (AUC 0.90 and 0.95, against 0.84 and 0.92; Table~\ref{tab:relabel}). For our method, the prior matters for the binyan, since most verbs occur mainly in one binyan: with a uniform prior, its AUC falls to 0.71 and 0.85. However, the prior matters little for verb forms (2.3\% instead of 1.7\%).

\begin{table}[t]
\centering\small\setlength{\tabcolsep}{3.5pt}
\begin{tabular}{@{}llrrrr@{}}
\toprule
Class & Past/future & Split & Control & Agree (\%) & ARI \\
\midrule
II-w/y & distinct & 14/26 & 0/19 & 95 & 0.82 \\
I-y & distinct & 7/24 & 1/19 & 98 & 0.92 \\
III-h & distinct & 10/25 & 1/38 & 93 & 0.83 \\
\midrule
strong & same & 1/35 & 0/33 & 50 & $-$0.12 \\
I-n & same & 0/27 & 0/12 & -- & -- \\
I-ʾ & same & 2/15 & 0/8 & 97 & 0.11 \\
\bottomrule
\end{tabular}
\caption{Splitting merged \emph{wayyiqtol} and \emph{yiqtol} cells without the MT tense. Past/future: distinct or the same according to \citet[108--109, 339]{benhayyim2000grammar}. Split: merged cells that split. Control: splits in cells with only one MT tense (a false-positive baseline). Agree: \% of occurrences whose group matches the MT tense. ARI: adjusted Rand index, which corrects this agreement for chance (1 = perfect, 0 = chance).}
\label{tab:disc}
\end{table}

\paragraph{Past and future without the MT tense.}\label{sec:discovery} The discovery step should recover the same distinctions without the MT tense. We merge each pair into one cell (in all binyanim, counting w\,+\,\emph{yiqtol} together with bare \emph{yiqtol}), ignore the MT tense, and split cells whose occurrences have two Samaritan forms (\S\ref{sec:method}). In the three classes with distinct past and future forms, 29--54\% of the merged cells split, and the two groups match past and future for 93--98\% of occurrences (Table~\ref{tab:disc}), as in \sh{yā̊ʾi} `(and) was' against \sh{yēyyi} `will be' (\heb{היה}). This includes I-y verbs, where past and future are spelled alike and differ only in unwritten vowels (\sh{tā̊låd} against \sh{tēlåd}). In the other classes, at most two merged cells split, and their groups do not match past and future (ARI near 0): apart from digitization errors, which we corrected, they reflect other differences from the MT, such as \heb{ויאמר}, which the MT reads in binyan \emph{qal}, `and he said' (Samaritan \sh{wyā̊ʾūmər}), but which Samaritan reads four times in binyan \emph{nifʿal}, \sh{wiyyā̊mər} `and it was said' (Table~\ref{tab:tags}).

\subsection{Beyond the MT labels}\label{sec:res-new}\label{sec:res-discover}
We then apply two of the steps beyond the MT labels: paired cells show how widespread a vowel change in \emph{wəqatal} is (Project), and splits within single cells show distinctions that the MT labels miss (Discover).

\paragraph{Wəqatal.}\label{sec:res-weqatal}
In Tiberian, \emph{wəqatal} differs from \emph{qatal} only in stress \citep[\S43]{jouon2006grammar}. In Samaritan, its first vowel can also differ, as in \sh{ayya} `was' but \sh{wēyya} `and will be'. Ben-Hayyim describes this change for \heb{היה} `be' and for the \emph{hifʿil} \citep[\S\S2.1.2.4, 2.1.2.6, 2.8.18]{benhayyim2000grammar}, and \citet[222--223]{florentin1996studies} describes a contrast between past \sh{ā̊} or \sh{a} and future \sh{ē} in verbs that have two \emph{qatal} patterns.

We measure how widespread the change is. After \emph{w-}, the first vowel of \emph{qatal} forms that begin with a vowel changes in 273 of 677 occurrences (Table~\ref{tab:app-weqatal}). Almost all of these are forms of \heb{היה} (204) or causative verbs (57), where Ben-Hayyim describes the change. In nouns that begin with a vowel, the first vowel almost never changes after \emph{w-} (3 of 559).

Florentin explains the \sh{ē} of \sh{wēyya} by analogy with the \emph{yiqtol} \sh{yēyyi} \citeyearpar[222 n.\,25]{florentin1996studies}. Our counts support this: in 203 of the 204 changed forms of \heb{היה}, the new vowel is that of the corresponding \emph{yiqtol}, including the plural \sh{wā̊yyu}, which has \sh{ā̊} like \sh{yā̊yyu}. The conjunction itself may also play a role, since the change occurs in a word that is not a verb: \heb{הנה} `behold' is \sh{inna}, but \heb{והנה} is always \sh{wēnna} (117 occurrences). In a sample of 60 w\,+\,\emph{qatal} forms, the specialist's judgments show no clear difference in meaning between forms that differ from the bare \emph{qatal} and forms that do not (Appendix~\ref{app:expert}). Appendix~\ref{app:wayq} gives more detail.

\begin{table*}[t]
\centering\small
\setlength{\tabcolsep}{8pt}
\begin{tabular}{@{}llllll@{}}
\toprule
& \multicolumn{2}{l}{Samaritan forms ($n$)} & & \multicolumn{2}{l}{Analysis of rarer form} \\
\cmidrule(r){2-3}\cmidrule(l){5-6}
SP & Common & Rarer & MT & TF SP & Grammars \\
\midrule
\heb{ישב} & \sh{yēšəb} (17) & \sh{yā̊šåb} (5) & ptc & qatal & qatal (BH; F\&T) \\
\heb{ויאמר} & \sh{wyā̊ʾūmər} (607) & \sh{wiyyā̊mər} (4) & qal & nif$^{*}$ & nif (BH; F\&T) \\
\heb{יצא} & \sh{yā̊ṣå} (6) & \sh{yiṣṣå} (3) & ptc & ptc & yiqtol (BH) \\
\heb{הלך} & \sh{ā̊lək} (9) & \sh{ā̊låk} (2) & ptc & ptc & qatal/ptc (BH) \\
\heb{ויבכו} & \sh{wyēbakku} (3) & \sh{wyēbēku} (2) & qal & pi$^{\dagger}$ & pi$^{\dagger}$ (F\&T) \\
\midrule
\heb{תעבד} & \sh{tēbbåd} (8) & \sh{tā̊bbåd} (4) & yiqtol & yiqtol & `worship' (BH; F\&T) \\
\heb{ומצא} & \sh{wmā̊ṣå} (3) & \sh{wmā̊ṣi} (2) & qatal & qatal & ptc `suffice' (F\&T) \\
\heb{הרבה} & \sh{arbi} (2) & \sh{arbå} (2) & inf.\,abs. & inf & inf.\ pattern (BH 217) \\
\bottomrule
\end{tabular}
\caption{Two Samaritan forms under one MT label. Top: one form is described as another verb form or binyan. Bottom: other distinctions. TF SP = Text-Fabric SP; BH = \citealp{benhayyim2000grammar}; F\&T = \citealp{florentin2025samaritan}; nif = \emph{nifʿal}; pi = \emph{piʿʿel}. $^{*}$3 of 4 (binyan tagged only in Genesis). $^{\dagger}$Analysis of the common form (Text-Fabric SP: Gen 50:3 only).}
\label{tab:tags}
\end{table*}

\paragraph{Splits within a cell.}\label{sec:beyond} Finally, we look for distinctions that the MT labels miss altogether: cells whose words have two Samaritan pronunciations. Of 808 verb cells, 18 split in this way, with each form occurring at least twice. Table~\ref{tab:tags} shows eight that the grammars explain. We found no explanation, or only a partial one, for the other 10, such as \sh{lāmmåd} and \sh{lā̊mmåd} for \heb{לעמד} `to stand'; we list them without interpretation in Table~\ref{tab:other-splits}.

In the first five of Table~\ref{tab:tags}, one form is that of another verb form or binyan. For example, \heb{ישב} `dwelling' is usually pronounced as a participle, \sh{yēšəb}, but five times as the \emph{qatal} form \sh{yā̊šåb}; Ben-Hayyim describes participles that are pronounced according to their time reference \citep[191, 330]{benhayyim2000grammar}. He also describes the \emph{nifʿal} \sh{wiyyā̊mər} \citep[178 n.\,119]{benhayyim2000grammar}, and Florentin \& Tal distinguish the \emph{qal} \sh{wyēbēku} `and they wept' from the \emph{piʿʿel} \sh{wyēbakku} `and they mourned' \citeyearpar[1104]{florentin2025samaritan}.

The other three involve neither another binyan nor another finite verb form:
\begin{itemize}\itemsep0pt
\item \heb{תעבד} `you shall serve' is \sh{tā̊bbåd} where it means `worship' and \sh{tēbbåd} where it means `labor' (\citealp[\S\S2.2.1.1.5--6]{benhayyim2000grammar}; \citealp[1106]{florentin2025samaritan}).
\item \heb{ומצא} is \sh{wmā̊ṣi} in Num 11:22 (`and would it suffice'), which Florentin \& Tal analyze as a passive participle \citep[632]{florentin2025samaritan}, and \sh{wmā̊ṣå} elsewhere (e.g., Num 35:27 `and finds').
\item \heb{הרבה} is \sh{arbå} where it is used as the adverb `much' (e.g., Gen 41:49) and \sh{arbi} where it is used as a verb (e.g., Gen 3:16). Ben-Hayyim lists the two as different infinitive patterns \citep[217]{benhayyim2000grammar}; the link to their use is our observation.
\end{itemize}
The BHSA labels miss all three distinctions. For \heb{תעבד} and \heb{ומצא}, the MT vowels are also identical, so the distinction exists only in Samaritan; for \heb{הרבה}, the MT has two forms as well (\tib{harbēh} `much' vs.\ \tib{harbâ}). Appendix~\ref{app:wayq} gives the specialist's explanations for the first two.

\section{Discussion and conclusion}\label{sec:discussion}\label{sec:conclusion}
We projected MT labels onto the Samaritan reading tradition, tested them against the Samaritan pronunciation, and searched for forms that the labels do not separate.

For the \emph{waw-consecutive}, this recovers the root classes in which Ben-Hayyim describes distinct past and future forms, and shows how often the two differ in each class. For \emph{wəqatal}, it shows that the first vowel changes after \emph{w-} mainly in \heb{היה} `be' and causative verbs, where he describes the change. In \heb{היה}, the new vowel is almost always that of the \emph{yiqtol}, which supports Florentin's explanation by analogy, although the conjunction may also play a role.

The pronunciation also shows where an MT label does not fit: half of our 14 test occurrences are among the 2\% of verbs flagged most strongly. Finally, some verbs have two Samaritan forms where the MT has one. The grammars explain some of these pairs by binyan, meaning or word class; we leave the others for future work.

An annotation copied from the MT would miss these distinctions. The same steps could be applied to other parts of speech and other reading traditions.

\subsection{Release}\label{sec:release}
We will release our code and all data and results: the SP--BHSA word links, the model scores, the specialist's judgments, and the forms corrected against the print. The Academy of the Hebrew Language has permitted the use of Ben-Hayyim's transcription and its release for non-commercial research under CC BY-NC, the license of the Text-Fabric SP, with credit in Hebrew and English (Acknowledgments).

\section*{Limitations}
Our data relies on Ben-Hayyim's transcription; future work could study additional recordings of Samaritan readings. Our study is limited to words with matching consonants in both texts, and focuses on waw-consecutive verbs, while our method could extend to broader categories. The pronunciation scorer ignores the context of the word, so many of the words it flags most strongly are false positives, such as labels that the spelling rules out. Our results rely on a digitized text, which may still include digitization errors, and on the judgments of a single specialist who is also an author; future work could use additional annotators, further validate the digitized text, and extend the method to other reading traditions.

\section*{Ethics statement}
We acknowledge the significance of the Samaritan Pentateuch as the liturgical text of the living Samaritan community. Our work aims to describe the grammar of Samaritan Hebrew and help document the Samaritan reading tradition, and our descriptive stance makes no claims about normative standards of reading, nor does it seek to evaluate or prescribe contemporary Samaritan liturgical practice.

\section*{Acknowledgments} The Samaritan reading-tradition transcription is from Ze'ev Ben-Hayyim, \emph{The Literary and Oral Tradition of Hebrew and Aramaic amongst the Samaritans}, Vol.~IV: \emph{The Words of the Pentateuch} (Jerusalem: The Academy of the Hebrew Language, 1977), used with the permission of the Academy of the Hebrew Language.

\begin{otherlanguage}{hebrew}
התעתיק של מסורת הקריאה השומרונית לקוח מתוך: זאב בן־חיים, עברית וארמית נוסח שומרון, כרך ד: מלי תורה (ירושלים: האקדמיה ללשון העברית, תשל"ז), ומובא ברשות האקדמיה ללשון העברית.
\end{otherlanguage}

We also thank Tal Sayag, Shai Gordin, and Colleen O'Brien for valuable input and feedback.

\section*{Generative AI Use Disclosure} Generative AI tools were used for assistance with writing, coding, and data analysis.

\bibliography{custom}

\appendix
\section{Transcription}\label{app:transcr}
Samaritan forms are cited in Ben-Hayyim's transcription. A macron marks a long vowel. A colon after a vowel marks an extra-long vowel, usually from contraction after a lost guttural, written only where it is not predictable. An apostrophe marks stress that is not on the penultimate syllable \citep[\S\S0.10--0.13, \S1.2.1, \S1.4.6]{benhayyim2000grammar}. The vowel \sh{a} is a low front vowel; \sh{å} is a low vowel pronounced further back, and its long form \sh{ā̊} is a back vowel that tends to be rounded; \sh{ə} is a short vowel between \sh{i} and \sh{e}, found only in closed syllables after the stress \citep[43--44, \S1.2.0]{benhayyim2000grammar}. Tiberian forms follow the academic transliteration of the SBL Handbook of Style, except in Figure~\ref{fig:verse}, which uses the phonological transcription of the BHSA \citep{roorda_bhsa_2023}.

\section{Historical and linguistic background}\label{app:ling-bg}

\paragraph{The reading traditions.} The Tiberian Masoretes, who added vowel and accent signs to an already fixed consonantal text, worked in Tiberias in the 8th--10th centuries CE \citep[15--17]{khan2020tiberian}. The Samaritan community likely split from the rest of Judaism between the 4th and 2nd c.\ BCE \citep[108]{kantor2020development}, and its reading reflects a Hebrew dialect spoken toward the end of the Second Temple period (which ended in 70 CE), sharing features with Mishnaic Hebrew and the Hebrew of the Dead Sea Scrolls \citep{florentin2013ehll}.

\paragraph{The short prefix conjugation.} Hebrew has two prefix conjugations, which differ visibly only in some weak verbs: a long form for the future, \tib{yāqûm} `he will rise', and a short form for the jussive, \tib{yāqōm} `may he rise', and, after \tib{wa-}, for the narrative past, \tib{wayyāqom} `and he rose'. The short form continues the Semitic preterite *\emph{yaqtul}, the long form the imperfective *\emph{yaqtulu} \citep[155--156, 206]{isaksson2024verb}. When final short vowels were lost, the two merged, except in weak root classes where the final vowel had already changed the shape of the stem; in strong verbs both are \tib{yimlōḵ}. \citet{florentin2013ehll} and \citet[110--111]{kantor2020development} suggest that the distinct Samaritan past forms (\sh{wyā̊låk} `and he went' vs.\ \sh{yēlåk} `he will go') arose by analogy with \emph{qatal}, whose vowels were imposed on \emph{yiqtol} to mark the past; Kantor calls such distinctions ``artificial (or non-etymological)'' \citep[110]{kantor2020development}. \citet[218--220]{florentin1996studies} also considers whether some of them preserve older prefix forms, but leans toward the analogy for the I-y verbs. We suggest, against the analogy, that they may continue the preterite, since they occur in the classes where Tiberian has a short \emph{wayyiqtol} (\tib{wayyāqom}, \tib{wayyēleḵ}, \tib{wayyiḇen}). The \emph{hifʿil} and I-ʾ verbs also have a short \emph{wayyiqtol}, but there the two forms differ in a single vowel (\tib{yaqṭîl} vs.\ \tib{wayyaqṭēl}), a difference that Samaritan vowel changes likely erased \citep{florentin2013ehll}.

\paragraph{Wəqatal.} For \emph{wəqatal}, Florentin describes a contrast between past \emph{qā̊tål} and future \emph{qētål} in verbs that have both patterns \citeyearpar[222--223]{florentin1996studies}, such as \sh{šāmāʾu} `they heard' (Num 14:14) and \sh{wšēmāʾu} `and they will hear' (14:13), but Ben-Hayyim had already noted this pair and suggested that \sh{wšēmāʾu} may be a \emph{qatal} form of the \emph{fēʿal} pattern \citep[171, \S2.9.4 n.]{benhayyim2000grammar}.

\section{Additional results}\label{app:wayq}
Table~\ref{tab:app-wayq} extends Table~\ref{tab:wayq} to all root classes and binyanim that have paired \emph{wayyiqtol} and \emph{yiqtol} cells. Table~\ref{tab:app-weqatal} gives the counts for \emph{wəqatal} (\S\ref{sec:res-weqatal}): how often the first vowel changes after \sh{w-}, in \emph{qatal} forms and in nouns and \emph{yiqtol} forms for comparison, and how often w\,+\,\emph{qatal} differs from the bare \emph{qatal}, by person.

\paragraph{Details for \emph{wəqatal}.} We ignore a word-initial ʿ or ʾ, which is not pronounced after \emph{w-}. Outside \heb{היה}, where 204 of 234 occurrences change, the first vowel changes in 69 of 443 occurrences of 37 verbs (16\%); 57 of the 69 are causative (MT \emph{hifʿil} or its passive, the \emph{hofʿal}). The change occurs almost only in forms that begin with \heb{ה} (261 of 375), and hardly in those that begin with \heb{א} (0 of 134) or \heb{ע} (2 of 147); the 10 \heb{ח}-initial cases are all \heb{וחי} \sh{wī}, a separate form of \heb{חיה} \citep[\S2.8.20]{benhayyim2000grammar}.

Ben-Hayyim attributes the change in the \emph{hifʿil} to the original \emph{h} of the binyan \citep[\S\S2.1.2.4, 2.1.2.6]{benhayyim2000grammar}, and tentatively connects the long vowel of \sh{wēnna} with the original vowel of the conjunction \citep[93, 318]{benhayyim2000grammar}. For \heb{והלכה} (Deut 24:2), he considers both the influence of the \emph{yiqtol} vowel, through the future meaning, and the loss of the guttural \citep[\S\S2.2.1.1.2, 6.3.4]{benhayyim2000grammar}. Almost none of the nouns in Table~\ref{tab:app-weqatal} begin with \heb{ה}, but nouns with the article \heb{ה} also rarely change after \emph{w-} (9 of 171).

Over all paired cells, 26\% of w\,+\,\emph{qatal} occurrences differ from the bare \emph{qatal} in their vowels or consonants. Almost all of these are in the third person, while the Tiberian stress normally shifts only in the 1cs and 2ms \citep[\S43]{jouon2006grammar}.

\paragraph{Details for the splits within cells.} There were 28 splits before we corrected the digitization errors found by our print check (Appendix~\ref{app:expert}), and 18 after. Table~\ref{tab:other-splits} lists the 10 that are not in Table~\ref{tab:tags}. The grammars discuss three of them in part: \sh{wā̊mår} in Lev 17:14 is a third-person form, `he said' \citep[528]{florentin2025samaritan}; Ben-Hayyim suspects a difference in meaning between \sh{yā̊bbår} and \sh{yēbbår} \citep[122]{benhayyim2000grammar}, and discusses the participles of \heb{נתן} \citep[190]{benhayyim2000grammar}. The SP spells the five \sh{yā̊šåb} without \emph{waw} (\heb{ישב}), which can be read as a \emph{qatal} form or as a participle.

For \heb{תעבד}, the prefix vowel follows the meaning in all second- and third-person singular prefix forms of the \emph{qal} without a suffix: \sh{ē} in all 13 forms meaning work or serving people, and \sh{ā̊} or \sh{ā} in all 5 meaning worship. Ben-Hayyim traces the two forms to the old prefix patterns *\emph{yaqtul} and *\emph{yiqtal} \citep[\S2.2.1.1.5]{benhayyim2000grammar}. The specialist suggests instead that they continue the old short and long prefix conjugations, *\emph{yaqtul} and *\emph{yaqtulu} (Appendix~\ref{app:ling-bg}).

For \heb{ומצא}, the specialist suggests that the difference is syntactic: \sh{wmā̊ṣå} begins its sentence and is likely a \emph{wəqatal}, while \sh{wmā̊ṣi} is the main clause of an unreal condition, a plain \emph{qatal}. More III-ʾ verbs and nouns are needed to test this.
\begin{table}[h]
\centering\footnotesize\setlength{\tabcolsep}{3pt}
\begin{tabular}{@{}llrrrrrr@{}}
\toprule
Class & Binyan & Pairs & Dist. & Part & Same & Occ. & $\neq$ \\
\midrule
III-h & qal & 24 & 11 & 5 & 8 & 628 & 42\% \\
III-h & piʿel & 4 & 2 & 0 & 2 & 26 & 88\% \\
III-h & hifʿil & 4 & 2 & 0 & 2 & 15 & 33\% \\
III-h & nifʿal & 2 & 1 & 0 & 1 & 12 & 8\% \\
III-h & hishtafʿel & 1 & 1 & 0 & 0 & 9 & 100\% \\
\addlinespace[2pt]
II-w/y & qal & 24 & 17 & 2 & 5 & 253 & 70\% \\
II-w/y & hifʿil & 16 & 5 & 1 & 10 & 54 & 13\% \\
\addlinespace[2pt]
I-y & qal & 18 & 6 & 6 & 6 & 229 & 60\% \\
I-y & hifʿil & 8 & 1 & 0 & 7 & 58 & 3\% \\
I-y & nifʿal & 3 & 1 & 0 & 2 & 6 & 17\% \\
I-y & hitpaʿel & 1 & 0 & 0 & 1 & 2 & 0\% \\
\addlinespace[2pt]
I-n & qal & 27 & 4 & 8 & 15 & 353 & 3\% \\
I-n & hifʿil & 6 & 0 & 1 & 5 & 23 & 4\% \\
I-n & nifʿal & 1 & 0 & 0 & 1 & 4 & 0\% \\
\addlinespace[2pt]
geminate & qal & 2 & 0 & 1 & 1 & 4 & 25\% \\
geminate & hifʿil & 1 & 0 & 0 & 1 & 2 & 0\% \\
geminate & piʿel & 2 & 0 & 0 & 2 & 2 & 0\% \\
\addlinespace[2pt]
I-ʾ & qal & 12 & 0 & 4 & 8 & 799 & 1\% \\
I-ʾ & nifʿal & 3 & 0 & 0 & 3 & 8 & 0\% \\
I-ʾ & hifʿil & 1 & 0 & 1 & 0 & 1 & 0\% \\
\addlinespace[2pt]
I-gutt & qal & 11 & 2 & 5 & 4 & 38 & 13\% \\
I-gutt & nifʿal & 1 & 0 & 0 & 1 & 1 & 0\% \\
I-gutt & hifʿil & 1 & 0 & 0 & 1 & 1 & 0\% \\
\addlinespace[2pt]
II-gutt & qal & 9 & 0 & 1 & 8 & 28 & 0\% \\
II-gutt & piʿel & 1 & 0 & 0 & 1 & 4 & 0\% \\
II-gutt & nifʿal & 1 & 0 & 0 & 1 & 3 & 0\% \\
\addlinespace[2pt]
III-ʾ & qal & 7 & 1 & 1 & 5 & 102 & 2\% \\
III-ʾ & piʿel & 2 & 1 & 1 & 0 & 5 & 40\% \\
III-ʾ & nifʿal & 1 & 1 & 0 & 0 & 1 & 100\% \\
\addlinespace[2pt]
strong & piʿel & 10 & 1 & 1 & 8 & 175 & 1\% \\
strong & qal & 31 & 2 & 4 & 25 & 141 & 5\% \\
strong & hifʿil & 6 & 1 & 1 & 4 & 30 & 7\% \\
strong & nifʿal & 3 & 0 & 0 & 3 & 8 & 0\% \\
\bottomrule
\end{tabular}
\caption{All root classes and binyanim with both MT wayyiqtol and bare yiqtol cells for some verb form (paired cells: same lexeme, binyan, person/gender/number, suffix). Dist./Part/Same: pairs whose wayyiqtol and yiqtol Samaritan forms share no form / some forms / are identical. Occ.: wayyiqtol occurrences. $\neq$: share of them whose Samaritan form never occurs in the paired yiqtol cell. Counts are after the print corrections.}
\label{tab:app-wayq}
\end{table}

\begin{table*}[t]
\centering\small
\begin{tabular}{@{}lllll@{}}
\toprule
SP & MT meaning & Form 1 ($n$) & Form 2 ($n$) & Occurrences of form 2 \\
\midrule
\heb{ואמר} & `and I said' & \sh{wēʾūmər} (12), \sh{wēmər} (1) & \sh{wā̊mår} (2) & Exod 4:23; Lev 17:14 \\
\heb{הוציא} & `he brought out' & \sh{ū'ṣī} (5) & \sh{ūṣi} (3) & Gen 14:18; Deut 7:8; 22:19 \\
\heb{כבד} & `honor' & \sh{kā̊bəd} (2) & \sh{kēbåd} (2) & Exod 20:12; Deut 5:16 \\
\heb{יעבר} & `he will pass' & \sh{yā̊bbår} (5) & \sh{yēbbår} (3) & Gen 33:14; Deut 3:28; 30:13 \\
\heb{נתן} & `giving' & \sh{nā̊tån} (38), \sh{nā̊tən} (13) & \sh{nētən} (1), \sh{nūtən} (1) & Exod 5:10; 16:29 \\
\heb{ראה} & `he saw' & \sh{rā̊:} (5) & \sh{rā̊ʾi} (2) & Lev 5:1; Num 23:21 \\
\heb{ולך} & `and go!' & \sh{wlek} (2) & \sh{wlik} (2) & Gen 22:2; 27:13 \\
\heb{לעבד} & `to serve' & \sh{lēbbåd} (15) & \sh{lābbåd} (1), \sh{lā̊bbåd} (1) & Exod 10:26; Deut 29:17 \\
\heb{לעשות} & `to do' & \sh{lāššot} (67) & \sh{wlāššot} (2) & Deut 15:5; 28:1 \\
\heb{לעמד} & `to stand' & \sh{lāmmåd} (2) & \sh{lā̊mmåd} (2) & Deut 10:8; 18:5 \\
\bottomrule
\end{tabular}
\caption{The 10 other splits: two Samaritan forms under one MT label, with occurrences.}
\label{tab:other-splits}
\end{table*}

\begin{table}[h]
\centering\small
\setlength{\tabcolsep}{4.5pt}
\begin{tabular}{@{}lrrrrrr@{}}
\toprule
\multicolumn{7}{@{}l}{First vowel changed after \sh{w-} (vowel-initial forms)} \\
\midrule
 & qatal & nouns & yiqtol \\
\% & 40 & 0.5 & 0 \\
$n$ & 677 & 559 & 35 \\
\midrule
\multicolumn{7}{@{}l}{w\,+\,\emph{qatal} $\neq$ bare \emph{qatal} of the paired cell} \\
\midrule
 & 3ms & 3fs & 3cp & 2ms & 1cs & all \\
\% & 37 & 56 & 32 & 5 & 4 & 26 \\
$n$ & 650 & 64 & 183 & 261 & 76 & 1,331 \\
\bottomrule
\end{tabular}
\caption{The w\,+\,\emph{qatal} contrast in Samaritan ($n$: forms compared).}
\label{tab:app-weqatal}
\end{table}
\section{Pronunciation scorer}\label{app:reading}
The pronunciation scorer predicts the Samaritan transcription one consonant at a time. Before training, we align each word's consonants with its transcription by edit distance, re-estimating the substitution, insertion and deletion costs from the alignments for four EM iterations. Each consonant is assigned the transcription segment aligned to it together with any vowels inserted after it (word-initial insertions go to the first consonant), so the target of a consonant is a short string such as \sh{yi}, \sh{ṣṣå} or the empty string. For each consonant with at least 50 training instances we fit a multinomial logistic regression ($C=1$) over its targets, with targets seen fewer than three times merged into one class; rarer consonants take their most frequent target. Features are the previous and next one and two consonants, the position from the start and end of the word (capped at 4), and the analysis, with verb form, binyan, root class and prefixes crossed with the position from the start, and person--gender--number and suffix with the position from the end. A word's log-probability is the sum over its consonants; the predicted pronunciation takes the best target for each consonant. The classifiers are cross-fitted over five folds by verse, so each word is scored by classifiers that have not seen it (the alignment costs are estimated on all words). To verify a label, we score the attested pronunciation under each verb form (\emph{qatal}, \emph{yiqtol}, \emph{wayyiqtol}, participles, infinitives, imperative), keeping the other labels (without person, gender or number where a form lacks them), and take $p(\text{label}\mid\text{pronunciation})\propto p(\text{pronunciation}\mid\text{consonants},\text{label})\,p(\text{label})$, with the prior $p(\text{label})$ from verb-form frequencies; for the binyan, the prior is the proportion of each binyan among the other occurrences of the same verb (leaving out the word itself), smoothed toward the overall binyan frequencies.

Over the five verse folds, the scorer predicts 88.2\% of held-out words exactly (character error rate 4.2\%).

\paragraph{Baselines.} The surprisal baseline scores the attested pronunciation under the MT label only, $-\log p(\text{pronunciation}\mid\text{consonants},\text{MT label})$, with the same scorer. The discriminative detector predicts each MT label directly from character 1--4-grams of the Samaritan form (TF-IDF, logistic regression), cross-fitted over five folds by verse.

\begin{table}[h]
\centering\small\setlength{\tabcolsep}{2.5pt}
\begin{tabular}{@{}lrrrr@{}}
\toprule
Score & \sh{yiṣṣå} & \sh{yā̊šåb} & \sh{ā̊låk} & \sh{wyiddāʾu} \\
\midrule
Generative (ours) & \textbf{0.2--0.3} & \textbf{1.4--1.7} & \textbf{3.8--3.9} & 67--74 \\
Surprisal & 5.1 & 13.6--14.8 & 15.6--16.1 & 19--34 \\
Discriminative & \textbf{0.2} & 6.7--10.5 & 3.7--4.8 & \textbf{9--16} \\
\bottomrule
\end{tabular}
\caption{For each form described by the grammars as pronounced like another verb form, the \% of the 16,568 verb occurrences flagged at least as strongly (lowest probability of the MT label, or highest surprisal); lower is better, random = 50 (range over occurrences; 3 \sh{yiṣṣå}, 5 \sh{yā̊šåb}, 2 \sh{ā̊låk}, 4 \sh{wyiddāʾu}). Table~\ref{tab:relabel} gives the 8th of the 14 values as the median.}
\label{tab:app-relabel}
\end{table}
\section{Alignment and discovery details}\label{app:align}
We keep the 74,916 word pairs whose consonants are identical or differ only in vowel letters (\emph{matres lectionis}), excluding words with characters the digitization could not recognize (0.8\%). They cover 94\% of MT \emph{wayyiqtol} (3,943 of 4,187) and 91\% of MT w\,+\,\emph{qatal}. In discovery, cells with more than two distinct forms (4 of the 18 splits) are divided into two groups by average-linkage clustering on normalized edit distance.

The alignment allows gaps for words found in only one text and one-to-two matches for words divided differently. Each candidate pair is scored by its similarity: highest when the two words have the same consonants; nearly as high when they differ only in vowel letters (word-internal \heb{ו}/\heb{י}, plene vs.\ defective spelling); high when both editions assign them the same lexeme, as the Text-Fabric SP and the BHSA share lexeme identifiers, even if the forms differ (e.g.\ in a prefix or ending); and otherwise a mix of shared letters, with the gutturals treated as one letter, and shared lexemes (Table~\ref{tab:app-align}).

\begin{table*}[t]
\centering\footnotesize\setlength{\tabcolsep}{3.5pt}
\begin{tabular}{@{}lrrrrr@{\hspace{1.5em}}rrrrrrr@{}}
\toprule
 & \multicolumn{5}{c}{Verses} & \multicolumn{7}{c}{Word pairs} \\
\cmidrule(r{1.5em}){2-6}\cmidrule(l){7-13}
Book & Equal & Eq.\,count & Mism. & SP only & MT only & Ident. & Orth. & Div. & Same lex. & Diff. & SP only & MT only \\
\midrule
Genesis & 746 & 586 & 201 & 0 & 0 & 18,797 & 688 & 13 & 731 & 270 & 356 & 72 \\
Exodus & 542 & 439 & 222 & 0 & 10 & 14,722 & 832 & 1 & 622 & 277 & 1,388 & 123 \\
Leviticus & 465 & 288 & 106 & 0 & 0 & 11,033 & 420 & 1 & 338 & 97 & 154 & 60 \\
Numbers & 758 & 397 & 134 & 0 & 0 & 14,885 & 732 & 1 & 480 & 218 & 770 & 58 \\
Deuteronomy & 414 & 398 & 145 & 0 & 2 & 12,847 & 542 & 5 & 604 & 168 & 329 & 87 \\
\midrule
All & 2,925 & 2,108 & 808 & 0 & 12 & 72,284 & 3,214 & 21 & 2,775 & 1,030 & 2,997 & 400 \\
\bottomrule
\end{tabular}
\caption{SP--BHSA alignment. Verses: \emph{equal} = same word count, all pairs identical or orthographic; \emph{eq.\ count} = same count, some pairs differ; \emph{mism.} = different counts; one side missing (Exod 30:1--10 and Deut 34:2--3 sit elsewhere in the SP). Word pairs: \emph{ident.} = same consonants; \emph{orth.} = same once word-internal \heb{ו}/\heb{י} are removed (plene/defective); \emph{div.} = same consonants divided differently (1:2, 2:1); \emph{same lex.} = same lexemes, different form; \emph{diff.} = different words. Identical and orthographic 1:1 pairs with an MT analysis form the analysis set.}
\label{tab:app-align}
\end{table*}

\section{Manual checks}\label{app:expert}
\paragraph{Expert judgments.}
For each item, shown in its verse with the MT vowels hidden by default, the specialist judged the verb's tense or mood, flagging uncertain cases. Because \sh{w-} is often a plain conjunction (`and he will do') rather than consecutive (`(and) he did'), the specialist compared, where possible, the same verb with and without \sh{w-} across its contexts. The first set has 29 prefix verbs: nine disagreements with the MT (the eight of \S\ref{sec:disagree} and one later found to be a digitization error), 10 MT w\,+\,\emph{yiqtol} forms whose Samaritan form is ambiguous, and 10 \emph{wayyiqtol} controls. The specialist added \emph{jussive} as a category, so the second set offers it; it has 41 prefix verbs from the II-w/y, I-y and III-h classes, selected with a classifier that predicts from the Samaritan form whether the MT has \emph{wayyiqtol} or \emph{yiqtol}: 10 MT w\,+\,\emph{yiqtol} forms with the highest scores for \emph{wayyiqtol}, 10 \emph{wayyiqtol} forms with the highest scores for \emph{yiqtol}, and 21 controls whose predicted form agrees with the MT. The third set has 60 MT w\,+\,\emph{qatal} forms, 28 whose form differs from the bare \emph{qatal} and 32 whose form does not (after the print check). Of the 28 changed forms, 23 were judged future, 2 past (e.g.\ Gen 15:6) and 3 unclear; of the 32 unchanged forms, 28 were judged future and 4 past (e.g.\ Exod 34:34, a habitual past). The specialist noted a prescriptive sense for 19 of the changed and 22 of the unchanged forms.

\paragraph{Print check.} Some unusual forms turn out to be errors in the digitized transcription, so we checked 455 forms against Ben-Hayyim's printed Vol.~IV. The first 215 (four of them in two of these groups, counted once) were all 130 expert items, the 31 discovery candidates (33 occurrences, counting a form repeated in a verse once) (\S\ref{sec:beyond}), the 18 occurrences of the less common form in the merged strong, I-n and I-ʾ cells that split (\S\ref{sec:discovery}), and the 40 verbs most strongly flagged by the scorer (\S\ref{sec:res-verify}); 25 were errors, all among the 124 chosen for an unusual form. Next, the 50 occurrences of the less common form in the splits within cells (\S\ref{sec:beyond}; four of them already checked) had 23 errors, most of them a spurious \sh{ē} next to \sh{š} (\sh{tēšēši} for \sh{tēšši} `you shall do'). Of all 126 other words with this pattern (\sh{šēš}, \sh{ēšē}, \sh{āē}, or a leading \sh{ē} before an initial \heb{ש}), 121 were errors. Finally, for 14 of the splits found up to this point (the 10 in Table~\ref{tab:other-splits}, \heb{ויבכו}, and three that turned out to be errors), we checked 68 more occurrences, mainly of the more common form (all of them, or four if there were more than six); 16 were errors, most of them a missing \sh{ē} after \sh{f} (\sh{tēfdi} for \sh{tēfēdi} `you shall redeem'). About 135 other words, mostly nouns, seem to have the same error; we have not checked them against the print, but correcting them does not change our counts for the \emph{waw-consecutive}, \emph{wəqatal} or the splits. In all, 185 forms were wrong; we will release the corrections (\S\ref{sec:release}).

\paragraph{Jussive.} The jussive shares the short stem of \emph{wayyiqtol} (Appendix~\ref{app:ling-bg}), so it can differ from the future where that stem stayed distinct. Samaritan keeps a distinct jussive almost only in III-h verbs \citep[\S2.9.9]{benhayyim2000grammar}: where the MT has a short (jussive) prefix form, III-h verbs take the Samaritan \emph{wayyiqtol} form without its \sh{w-} (13 of the 15 that match only one of the two forms of the same verb), so that here Samaritan, like the MT (\tib{yəhî} `let there be' vs.\ \tib{yihyeh} `will be'), has a distinct jussive: Gen 1:3 has \sh{yā̊ʾi} `let there be' and, in the same verse, \sh{wyā̊ʾi} `and there was', against the future \sh{yēyyi}; similarly \sh{wyāl} `and let it come up' (Exod 10:12; future \sh{yēlli}). II-w/y verbs take the future form (7 of 7). Outside III-h, jussive and future are not distinguished: \sh{wyābāʾu} is a jussive in Exod 14:16 and a future in 14:17. In the second set, the specialist judged w\,+\,\emph{yiqtol} forms to be jussives about equally often whether the classifier predicted \emph{wayyiqtol} or \emph{yiqtol} (7 of 10; 7 of 11).

\begin{table}[t]\centering\footnotesize
\setlength{\tabcolsep}{4pt}
\resizebox{\columnwidth}{!}{%
\begin{tabular}{@{}llllll@{}}
\toprule
Verse & SP & Samaritan & \multicolumn{2}{l}{MT} & Sam.\ pattern \\
\midrule
Gen 27:29 & \sam{ࠅࠉࠔࠕࠇࠅࠅ} & \sh{wyištā̊bbu} & \heb{וְיִשְׁתַּחֲוּוּ} & w\,+\,\emph{yiqt.} & \emph{wayy.} \\
Gen 30:3 & \sam{ࠅࠕࠋࠃ} & \sh{wtā̊låd} & \heb{וְתֵלֵד} & w\,+\,\emph{yiqt.} & \emph{wayy.} \\
Exod 10:12 & \sam{ࠅࠉࠏࠋ} & \sh{wyāl} & \heb{וְיַעַל} & w\,+\,\emph{yiqt.} & \emph{wayy.} \\
Num 23:10 & \sam{ࠅࠕࠄࠉ} & \sh{wtā̊ʾi} & \heb{וּתְהִי} & w\,+\,\emph{yiqt.} & \emph{wayy.} \\
Num 32:40 & \sam{ࠅࠉࠔࠁ} & \sh{wyiššåb} & \heb{וַיֵּשֶׁב} & \emph{wayy.} & \emph{yiqt.} \\
Deut 4:47 & \sam{ࠅࠉࠉࠓࠔࠅ} & \sh{wyīrā̊šu} & \heb{וַיִּירְשׁוּ} & \emph{wayy.} & \emph{yiqt.} \\
Deut 30:12 & \sam{ࠅࠉࠒࠇࠄ} & \sh{wyiq'qā} & \heb{וְיִקָּחֶהָ} & w\,+\,\emph{yiqt.} & \emph{wayy.} \\
Deut 30:13 & \sam{ࠅࠉࠒࠇࠄ} & \sh{wyiq'qā} & \heb{וְיִקָּחֶהָ} & w\,+\,\emph{yiqt.} & \emph{wayy.} \\
\bottomrule
\end{tabular}}
\caption{The eight places where the Samaritan form has the vowel pattern of the other MT category of the same verb form (identical consonants; \emph{wayy.}\ = \emph{wayyiqtol}, \emph{yiqt.}\ = \emph{yiqtol}, w\,+\,\emph{yiqt.}\ = w\,+\,\emph{yiqtol}). Judging each verse with the MT vowels hidden by default, the specialist gave every one the MT's tense; Gen 30:3, Exod 10:12 and Num 23:10 were judged jussive (\S\ref{sec:disagree}).}
\label{tab:dis}
\end{table}

\end{document}